\documentclass[letterpaper, 10 pt, conference]{ieeeconf}  

\IEEEoverridecommandlockouts                              

\usepackage{amssymb}  
\usepackage{booktabs}
\usepackage{graphicx}
\usepackage{amsmath}
\usepackage{multirow}

\usepackage{soul}

\usepackage[hidelinks]{hyperref}
\DeclareMathOperator*{\argmax}{arg\,max}

\title{\LARGE 
\bf PrefNBV: Learning Next-Best-View Policy from Vision-Language Model Preferences for Robotic Grasping
}

\author{Tae Hyeon Kweon, Dong Il Park and Soo Jeon
\thanks{T. H. Kweon and S. Jeon are with the Department of Mechanical and Mechatronics Engineering, University of Waterloo, Waterloo, ON N2L 3G1, Canada (e-mail: thkweon@uwaterloo.ca; soojeon@uwaterloo.ca), and D. I. Park is with the Advanced Robot Research Center, Korea Institute of Machinery and Materials (KIMM), Daejeon 34103, South Korea (e-mail: parkstar@kimm.re.kr).
}
}

\begin{document}

\maketitle
\thispagestyle{empty}
\pagestyle{empty}

\begin{abstract}
Active viewpoint selection is critical for robotic grasping in cluttered scenes, where a single observation often leaves the target occluded. Existing next-best-view (NBV) methods rely on hand-crafted geometric or semantic information gain, or query vision-language models (VLMs) at inference time at the expense of latency. We propose \textbf{PrefNBV}, a new NBV policy trained from offline VLM preferences over candidate viewpoints augmented with predicted grasp poses. By scoring views with grasp candidates overlaid, the VLM provides grasp-aware viewpoint rankings that are used to train a lightweight network to predict the next-best view from the current observation in a single forward pass, without VLM queries or candidate rendering at inference. 
In simulation, PrefNBV achieves the highest grasp success rate (77.5\% vs.\ 69.5\% for the strongest baseline) and reduces the abort rate from 17.8\% to 5.3\%.
Its scoring time stays nearly constant as the number of candidates grows, making it 2.3$\times$ faster than voxel-based baselines on the same CPU for 64 candidates.
On a real robot, PrefNBV succeeds in 14 of 15 trials across three cluttered scenes, compared with 11 of 15 for the strongest baseline.
These results show that offline VLM preferences are an effective supervision source for grasp-aware active perception. Project page: \url{https://prefnbv.github.io}.

\end{abstract}

\section{Introduction}
Robotic grasping in cluttered environments often requires actively selecting informative viewpoints before attempting a grasp~\cite{morrison2019multi}.
When the target object is partially occluded or poorly observed, moving the camera to a better viewpoint can significantly improve perception and grasp planning.
This problem is commonly formulated as next-best-view (NBV) selection~\cite{connolly1985determination}, where the robot chooses a camera pose that is expected to provide the most useful information about the scene.

Existing NBV methods for grasping typically focus on one or two types of information at a time: geometric approaches reduce volumetric uncertainty~\cite{breyer2022closed}, semantic-aware methods incorporate object labels into occlusion reasoning~\cite{dai2025active,kweon2026semantic}, and learned approaches predict future grasp quality or affordance from the current observation~\cite{ma2024active, zhang2023affordance}.
While each captures useful information, these approaches do not jointly reason about visibility, object semantics, and grasp feasibility.
Such joint reasoning is important for determining whether a candidate view will actually reveal graspable regions of a specific target, rather than merely improve scene observability in a more general sense. Capturing this interaction is difficult with hand-crafted rules or models trained on individual signals.

Vision-language models (VLMs) are a natural fit for this kind of joint reasoning. Trained on diverse image-text data, they can identify objects, reason about occlusion, and assess spatial relations directly from 2D images. Given a current view and a candidate next view, a VLM can judge whether the candidate better reveals the target object. However, judging graspability directly from a view is harder, as it requires reasoning about specific grasp poses, not just visibility. 
For example, GraspView~\cite{wang2025graspview} queries a VLM on rendered candidate views at each view-selection step, introducing online VLM latency.

\begin{figure}[t]
    \centering
    \includegraphics[width=1\linewidth]{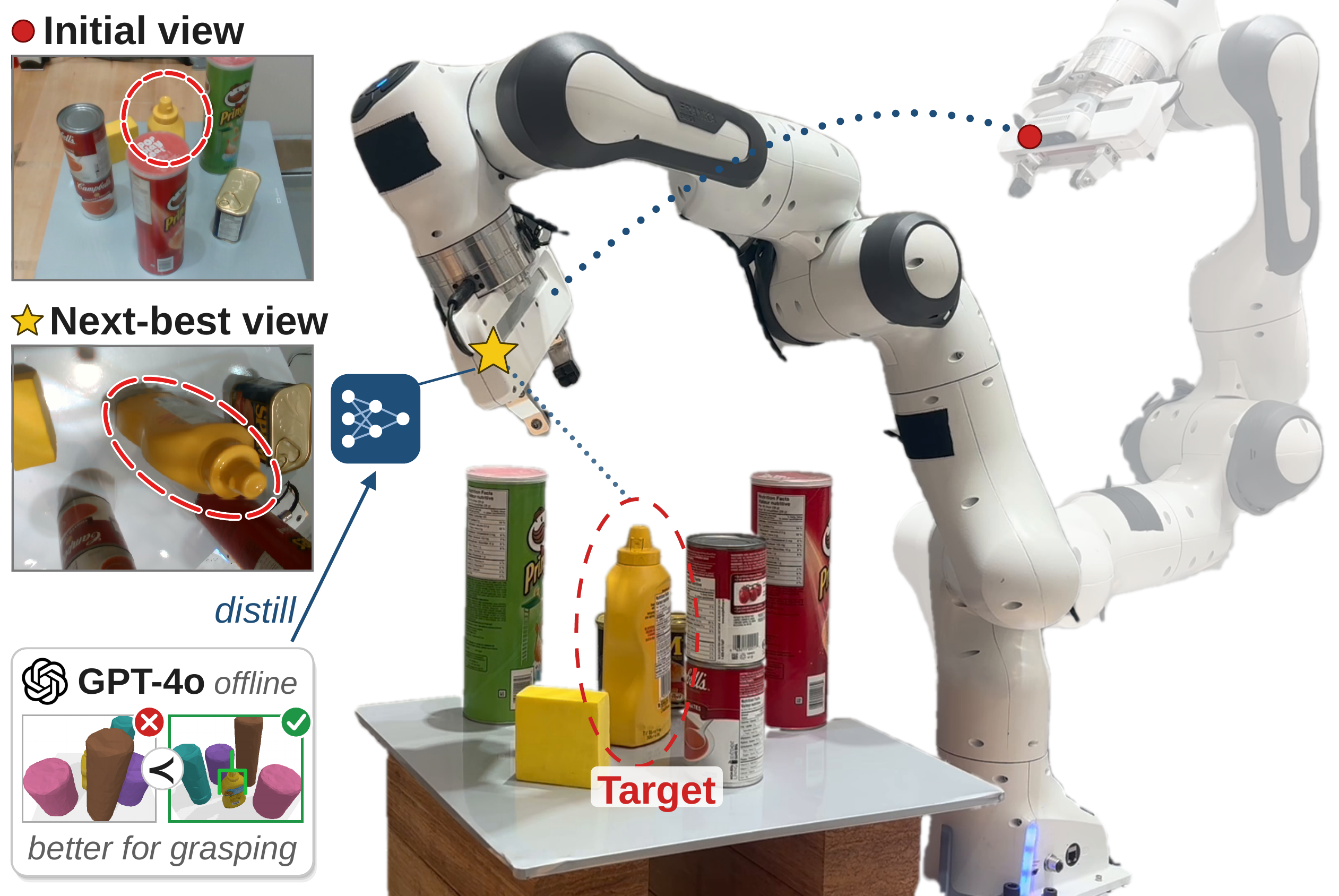}
    \caption{\textbf{PrefNBV.} The target is occluded in the initial view. A view scorer trained offline on GPT-4o view preferences selects the next-best view, where the target is visible, without querying a VLM on the robot.}
    \label{fig:intro}
\end{figure}

\begin{figure}[t]
    \centering
    \includegraphics[width=1\linewidth]{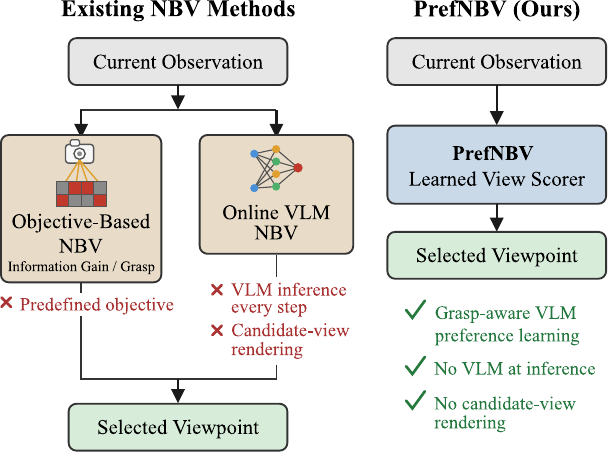}
    \caption{Existing NBV methods rely on predefined objectives, such as information gain or grasp-related criteria, or require online VLM reasoning. PrefNBV instead uses a lightweight view scorer trained offline on grasp-aware VLM preferences, requiring no VLM inference or candidate-view rendering at deployment.}
    \label{fig:overview}
\end{figure}

In this work, we propose \textbf{PrefNBV}, an NBV policy distilled from grasp-aware VLM viewpoint preferences (see Fig.~\ref{fig:intro}).
We use a VLM as a \emph{teacher} to generate viewpoint preference labels offline from candidate views augmented with predicted grasp poses. These labels are then used to train the PrefNBV \emph{student} network.
At inference, the trained network selects the NBV using only the current observation, consisting of RGB image, target region of interest (ROI), and target depth and the relative poses of the candidate viewpoints, represented by their elevation and azimuth angle offsets. Thus, candidate views need not be rendered or processed at inference, enabling NBV selection without VLM queries or candidate-view images. Our main contributions are:
\begin{itemize}
    \item We present PrefNBV, a lightweight NBV policy distilled from these preferences that scores candidate views based on target visibility and grasp feasibility in a single forward pass, with no VLM queries or candidate view rendering at inference.
    \item We propose a grasp-aware VLM labeling strategy that augments candidate views with predicted grasp poses, grounding viewpoint preferences in explicit grasp proposals alongside target visibility.
\end{itemize}

\section{Related Work}
\subsection{Next-Best-View for Grasping}
Early NBV methods select views by maximizing geometric information gain~\cite{breyer2022closed, schaub2024probabilistic}, while subsequent work incorporates grasp-oriented objectives such as grasp quality entropy~\cite{morrison2019multi}, grasp affordances~\cite{zhang2023affordance}, or neural grasp-quality fields~\cite{ma2024active}. More recently, VLMs have been incorporated into NBV planning for grasping~\cite{dai2025active, shi2025viso,kweon2026semantic}, leveraging their visual and semantic reasoning capabilities. In several of these methods, VLMs primarily support target localization or semantic reasoning, while viewpoint selection is still governed by geometric or semantic objectives. GraspView~\cite{wang2025graspview} more directly uses a VLM to score rendered candidate views based on visibility and grasp suitability, but its evaluation is not explicitly grounded in predicted grasp poses and requires VLM queries at each view-selection step. DiNBV-Grasp~\cite{xie2026dinbv} distills VLM-based viewpoint scores into a lightweight predictor for global NBV planning. Its deployed predictor still evaluates rendered candidate views.

In contrast, our approach uses candidate views augmented with predicted grasp poses to obtain grasp-aware VLM preferences offline. These preferences supervise a lightweight NBV policy that scores candidate viewpoints using only the current observation and relative viewpoint coordinates, eliminating both VLM queries and candidate-view rendering at inference (see Fig.~\ref{fig:overview}). 

\subsection{Vision-Language Models for Robotic Grasping}
Recent works have demonstrated that VLMs can reason about grasping from visual observations. OWG (Open-World Grasping)~\cite{tziafas2024towards} uses GPT-4V to rank grasp candidates based on contact reasoning, demonstrating that VLMs can assess physical grasp pose candidates when they are explicitly presented in the image. 
ThinkGrasp~\cite{qian2024thinkgrasp} leverages GPT-4o for strategic grasping in cluttered scenes, while AffordGrasp~\cite{tang2025affordgrasp} and OVAL-Grasp~\cite{tong2025ovalgrasp} use vision-language reasoning to identify task-relevant or graspable affordance regions from implicit user instructions. 

These methods focus primarily on grasp reasoning from available observations rather than actively selecting camera viewpoints to improve subsequent grasping. 
In contrast, our work leverages VLM grasp reasoning offline for active viewpoint selection, with the VLM ranking candidate views according to both target visibility and grasp feasibility.

\subsection{Knowledge Distillation for Robot Policies}
Knowledge distillation~\cite{hinton2015distilling} transfers knowledge from a computationally expensive teacher model to a smaller student model by training the student to reproduce the teacher's predictions or behavior. In robotics, distillation has been used to compress large generalist policies into specialized experts~\cite{juelg2025refinedpolicydistillationvla} and to distill sampling-based planning pipelines into end-to-end policies~\cite{ha2023scaling}. 
A related variant, privileged-information distillation~\cite{lopez2015unifying}, 
allows the teacher to access information that is unavailable to the student at deployment. 

Our setting follows a similar principle: the VLM teacher evaluates rendered candidate views augmented with predicted grasp poses, whereas the student (i.e., PrefNBV) learns from the resulting viewpoint preferences and operates using only the current observation and compact candidate-pose representations at inference. This removes the need for both rendering candidate-view images and querying a VLM during deployment.

\subsection{Learning from VLM Preferences}
There has been growing interest in using VLMs as preference annotators to generate training supervision, rather than querying them directly at inference.
RL-VLM-F~\cite{wang2024rlvlmf} queries a VLM for pairwise preferences over agent observations conditioned on a task description and learns a reward function from the resulting preference labels without human annotation. 
Offline RL-VLM-F~\cite{venkataraman2025realworld} extends this to offline data, generating preference labels from pre-collected trajectories to learn a reward function.
PrefVLM~\cite{ghosh2025preference} combines VLM-generated trajectory preferences with targeted human feedback to mitigate label noise, while PLARE~\cite{luu2025policy} uses VLM-generated pairwise trajectory preferences for direct policy learning.
We apply this offline preference-learning paradigm to active viewpoint selection for robotic grasping. Specifically, a VLM ranks candidate views augmented with predicted grasp poses, providing supervision for a policy that selects viewpoints using only the current observation and relative candidate poses.

\begin{figure*}[t]
    \centering
    \includegraphics[width=1\linewidth]{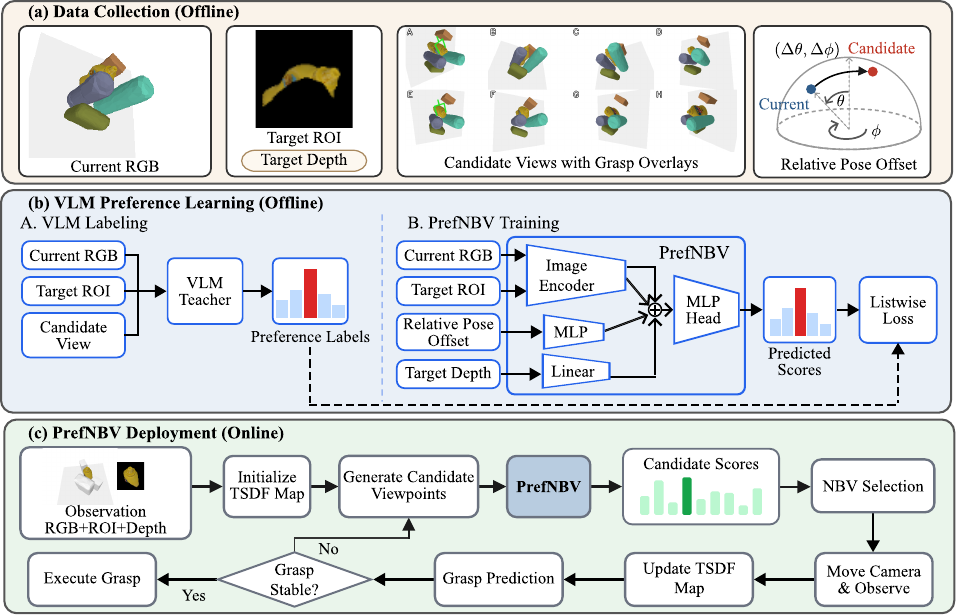}
    \caption{\textbf{Overview of the PrefNBV framework}. 
    (a) Offline data collection: current RGB, target ROI and depth, candidate views with grasp overlays, and relative pose offsets.
    (b) Offline VLM preference learning: a VLM teacher generates preference labels for candidate views and PrefNBV is trained with a listwise objective to predict the VLM-derived preferences. 
    (c) Online deployment: PrefNBV scores candidate viewpoints from the current observation and relative pose information, enabling next-best-view selection without online VLM inference or candidate-view rendering.}   
    \label{fig:pipeline}
\end{figure*}

\section{Problem Statement}
We consider language-conditioned target grasping in a cluttered tabletop environment using an eye-in-hand RGB-D camera. 
Given a language query $L$ specifying a target object, the robot must identify the target and execute a stable grasp under occlusion, where a single initial viewpoint is typically insufficient for reliable grasp planning.
At each step $t$, the robot receives an RGB-D observation $I_t \in \mathbb{R}^{H \times W \times 4}$ from camera pose $\xi_t\in  \mathrm{SE}(3)$ and integrates the accumulated observations into a scene representation $\mathcal{M}_t$. 
The robot selects a next viewpoint $\xi_{t+1}$ from a set of candidate viewpoints $\mathcal{X}_t$, integrates the new observation, and then executes a grasp pose $g \in \mathrm{SE}(3)$ on the target.
The task is considered successful if the executed grasp lifts the target object specified by $L$.
In this work, the robot acquires one next-best view after the initial observation before executing a grasp, so the problem reduces to selecting the candidate viewpoint that best enables a successful grasp of the target.

\begin{figure*}[t]
    \centering
    \includegraphics[width=1\linewidth]{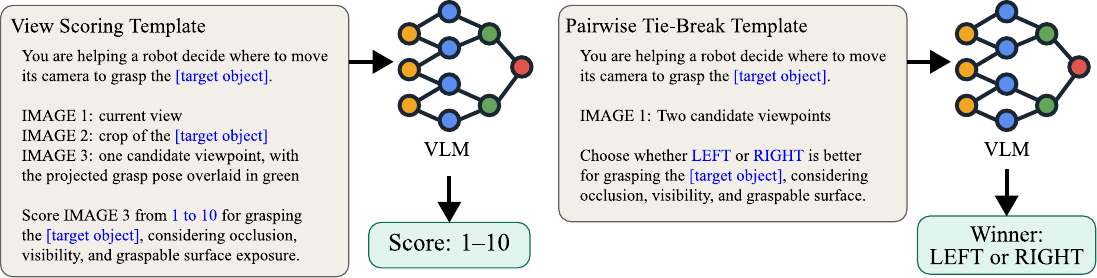}   
    \caption{VLM labeling prompts. The scoring prompt is applied to each candidate view independently, producing a score from 1 to 10 based on occlusion, visibility, and graspable surface exposure. When candidates tie for the highest score, the pairwise tie-resolution prompt selects a winner between the tied views.}
    \label{fig:vlmquery}
\end{figure*}

\section{Method}
\subsection{System Overview}
We propose a viewpoint scoring policy for active grasping in cluttered scenes, trained from VLM preferences over candidate viewpoints augmented with predicted grasp poses. By distilling VLM grasp reasoning offline, our system selects informative viewpoints at inference without requiring VLM queries or candidate-view rendering.

Our framework consists of three modules: (i) a target grounding module that produces a target mask from the language query and current RGB image using Grounding DINO~\cite{liu2024grounding} and Segment Anything Model (SAM)~\cite{kirillov2023segment}, 
(ii) a grasp proposal module that fuses RGB-D observations into a truncated signed distance function (TSDF) volume and queries Volumetric Grasping Network (VGN)~\cite{breyer2021volumetric} for 6 Degrees of Freedom (DoF) grasp candidates, and (iii) PrefNBV, a viewpoint scoring policy that selects the next informative viewpoint. The perception and grasp modules are pre-trained and fixed.

We train PrefNBV in three stages, as illustrated in Fig.~\ref{fig:pipeline}: (1) offline data collection in simulation, where we capture candidate viewpoints across diverse cluttered scenes (Fig.~\ref{fig:pipeline}(a)); (2) VLM-based preference labeling, where the VLM ranks candidate views augmented with predicted grasp poses (Fig.~\ref{fig:pipeline}(b)-A); and (3) training PrefNBV on the resulting rankings (Fig.~\ref{fig:pipeline}(b)-B). 

\subsection{Data Collection}
We collect training data in PyBullet~\cite{coumans2016} simulation using cluttered tabletop scenes with partially occluded target objects from the YCB dataset~\cite{calli2015ycb}.
For each scene, the robot observes the environment from a randomized initial viewpoint. 
Scenes are filtered to ensure the target object is at least 50\% occluded from the initial viewpoint, focusing training on challenging partial occlusion scenarios.

From the initial viewpoint, we render: (i) the current RGB image, (ii) a masked target ROI containing only the visible portion of the target object, and (iii) $K$ candidate RGB images from sampled viewpoints.
For each scene, we sample $K$ candidate viewpoints by drawing random elevation and azimuth angles, giving diverse coverage of the hemisphere.
The target depth is estimated as the mean depth over the visible target pixels in the initial view.

For each candidate view, we record the relative pose offset from the current viewpoint and generate a grasp proposal by fusing the accumulated observations into a TSDF volume and querying VGN.
We use VGN because it operates directly on TSDF volumes, allowing grasp proposals to improve as additional viewpoints reduce occlusion and enrich the accumulated scene representation.

\subsection{VLM Labeling}
Rather than reasoning over 3D volumetric representations, we leverage a VLM to evaluate candidate viewpoints from 2D rendered observations.
Specifically, we use GPT-4o~\cite{openai2024gpt4ocard} for offline annotation. For each candidate view, the VLM receives the current RGB image, the target ROI, and the candidate-view image overlaid with its predicted grasp poses. The VLM assigns each candidate a score from 1 to 10 according to how well the view reveals graspable regions of the target, considering both target visibility and occlusion.

Position bias is a documented failure mode of both large language models (LLMs)~\cite{pmlr-v235-lee24t, zheng2023judging} and VLMs~\cite{Tian_2025_CVPR, atabuzzaman-etal-2025-benchmarking}, where the ordering or placement of presented options can influence model preferences.
To reduce this effect, we score candidate views individually, thereby avoiding inter-candidate positional cues within a single query.
Since the VLM often assigns the same highest score to several candidates, we resolve top-score ties using pairwise comparisons between the tied views. Each pair is queried twice with the presentation order reversed. If both queries agree on the preferred view, the winning candidate receives one vote; otherwise, the comparison is treated as ambiguous and each candidate receives half a vote. 
Candidates with more votes then receive larger soft labels for training, and candidates with equal votes share equally, as described next.

Beyond tied top scores, raw VLM scores are often closely clustered, causing a direct softmax to produce near-uniform targets, while a low softmax temperature can suppress meaningful near-ties.
We therefore group candidates into three score-based tiers and assign fixed fractions of probability mass to the tiers (0.70/0.27/0.03). 
The top tier contains the candidates with the highest score, the second tier the candidates with the next-highest score, and the third tier the rest. 
Within each tier, candidates with higher scores, or more votes among tied top candidates, receive larger shares.
Each lower-tier candidate is also kept below every candidate in the tier above, and the excess mass goes to the top tier.
The prompts used for individual view scoring and pairwise tie-breaking are shown in Fig.~\ref{fig:vlmquery}.

\subsection{Network}
We train PrefNBV, a lightweight network, to approximate the VLM's viewpoint preferences, enabling real-time next-best-view selection without querying the VLM at inference. 

To encode candidate viewpoints, we re-parameterize the camera pose $\xi\in \mathrm{SE}(3)$ using a compact viewpoint representation
\begin{equation}
    \mathbf{p} = (\lambda, \phi; r, \mathbf{d}),
\end{equation}where $\lambda$ and $\phi$ are the elevation and azimuth angles on a hemisphere centered at the workspace centroid $\mathbf{c}$, $r$ is its radius, and $\mathbf{d}$ is the camera's look-at direction. 
All candidate viewpoints share a fixed radius $r = r_0$ and are oriented toward $\mathbf{c}$, so each viewpoint $\textbf{p}$ is fully specified by $(\lambda, \phi)$. 
Let $\lambda_t$ and $\phi_t$ denote the elevation and azimuth angles of the current viewpoint at step $t$, respectively. The relative pose of the $i$-th candidate viewpoint is represented by the angular offsets (see the rightmost block of Fig.~\ref{fig:pipeline}(a))
\begin{equation}\label{eq:Delta p}
\Delta\mathbf{p}_i=(\Delta\lambda_i, \Delta\phi_i) = (\lambda_i - \lambda_t, \phi_i - \phi_t),\quad i\in\{1,...,K\}.
\end{equation}
The network takes as input the current RGB image and the target ROI, the candidate pose offsets $\Delta\mathbf{p}_i$, and estimated target depth. 
The RGB image and the target ROI are encoded using a shared, frozen DINOv2 backbone~\cite{oquab2024tmlr-dinov2}; the pose offsets are encoded using sinusoidal features followed by an MLP; and the target depth is encoded using a linear layer. The resulting features are concatenated and passed through an MLP head to produce a score for each candidate viewpoint (see Fig.~\ref{fig:pipeline}(b)-B).

\subsection{Training}
Candidate-view images and per-candidate grasp proposals are available to the VLM teacher during offline data collection but are unavailable to the student at inference without moving the camera. We therefore treat them as privileged information. The VLM-derived soft label $\bar{y}_i$ represents the teacher's relative preference for the $i$-th candidate viewpoint. The student is trained to reproduce these preferences using only the current observation (denoted by $I_t$), the masked target ROI (denoted by $R_t$), the estimated target depth (denoted by $d_t$) and candidate pose offsets ($\Delta\mathbf{p}_i$, see Eq. \eqref{eq:Delta p}), without access to candidate-view images or grasp proposals.

The network is trained using a listwise softmax cross-entropy loss $\mathcal{L}$ over VLM-derived soft labels:
\begin{equation}
    \mathcal{L} = -\sum_{i=1}^{K} \bar{y}_i \log \frac{\exp\left(f_\theta(I_t,R_t,d_t,\Delta\mathbf{p}_i)\right)}{\sum_{j=1}^{K} \exp\left(f_\theta(I_t,R_t,d_t,\Delta\mathbf{p}_j)\right)},
\end{equation}
where $f_\theta(I_t,R_t,d_t,\Delta\mathbf{p}_i)$ denotes the predicted score for the $i$-th candidate viewpoint. This listwise formulation encourages the student to capture the teacher's relative preferences across all candidates simultaneously. We freeze the pretrained DINOv2 backbone and train only the pose encoder, depth encoder, and fusion head.
We collect 500 simulated scenes and train for 50 epochs with AdamW~\cite{loshchilov2019decoupled}.

\subsection{Inference}
At the initial viewpoint, the RGB-D observation is integrated into the TSDF volume and the target is localized using the grounding module.
At each step $t$, candidate viewpoints are uniformly spaced on a hemisphere of radius $r_0$ centered at the workspace centroid, oriented toward the workspace center.
Candidates that are not reachable by inverse kinematics are discarded. PrefNBV scores each candidate using the current observation and its relative angular offset, and the next view is selected as
\begin{equation}
\xi_{t+1}^* = \argmax_{\xi_i \in \mathcal{X}_t^{\mathrm{reach}}} f_\theta(I_t, R_t, d_t, \Delta\mathbf{p}_i),
\end{equation}
where $\mathcal{X}_t^{\mathrm{reach}} \subseteq\mathcal{X}_t$ denotes the set of reachable candidate viewpoints at step $t$. 
The image, ROI, and depth features are computed once per step and shared across all candidates, so all candidates are scored in a single forward pass at nearly constant cost in $K$.
The highest-scoring candidate is selected as the next-best view, and the robot moves to the selected viewpoint $\xi_{t+1}^*$ to acquire a new RGB-D observation. The new observation is integrated into the accumulated TSDF volume, from which VGN predicts grasp candidates.
The robot then executes the highest-quality VGN grasp on the target with quality above a threshold.

\begin{figure}[t]
    \centering
    \includegraphics[width=0.8\linewidth]{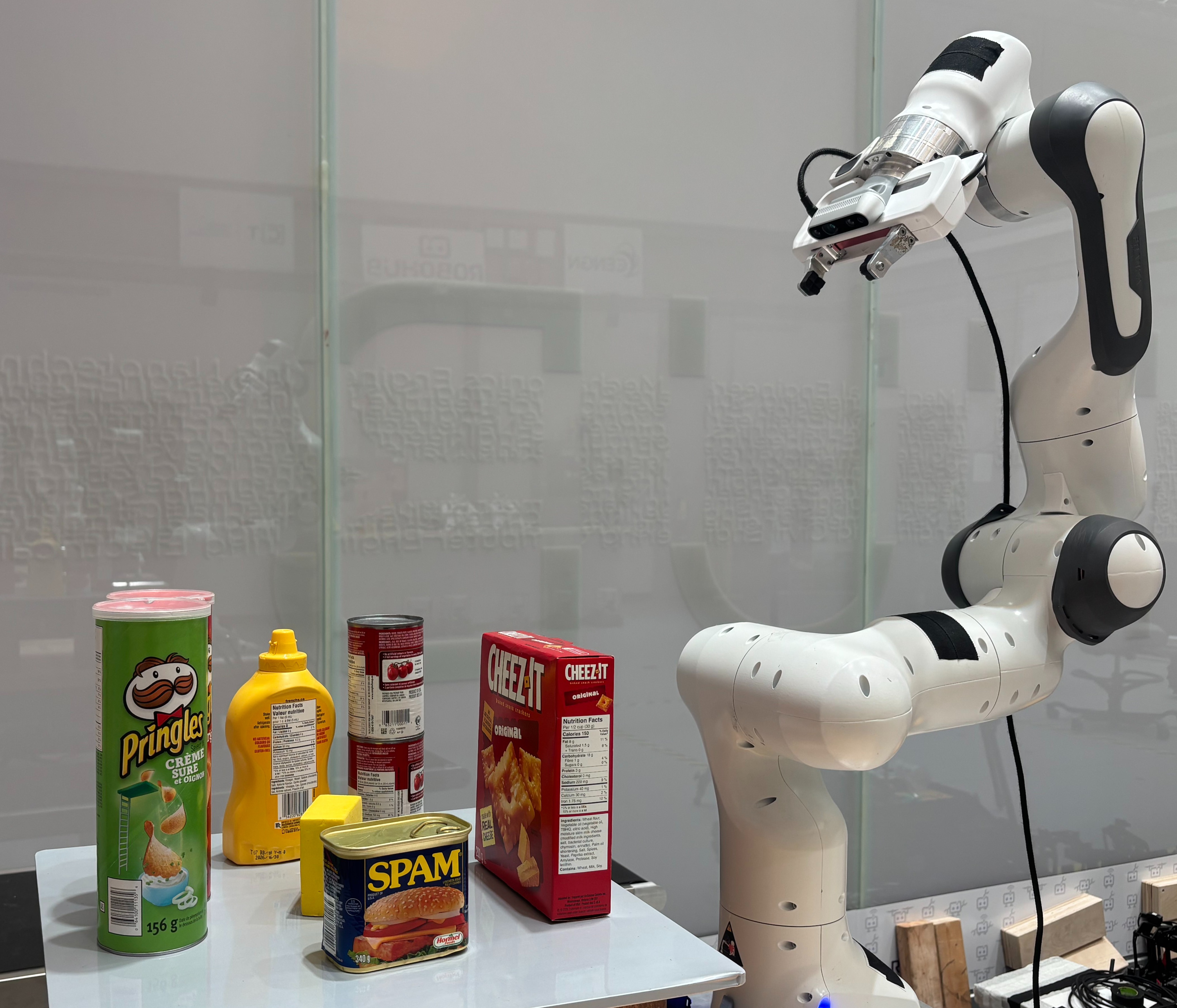}
    \caption{Real-world experimental setup with a Franka Emika Panda equipped with an eye-in-hand Intel RealSense D435i RGB-D camera.}
    \label{fig:real_setup}
\end{figure}

\begin{figure*}[t]
    \centering
    \begin{minipage}[t]{0.24\textwidth}
        \centering
        \includegraphics[width=\linewidth]{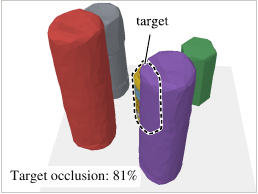}\\
        {\footnotesize (a) View 1 (initial)}
    \end{minipage}%
    \hfill
    \begin{minipage}[t]{0.24\textwidth}
        \centering
        \includegraphics[width=\linewidth]{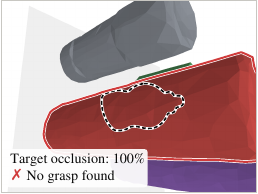}\\
        {\footnotesize (b) View 2: Semantic IG NBV}
    \end{minipage}%
    \hfill
    \begin{minipage}[t]{0.24\textwidth}
        \centering
        \includegraphics[width=\linewidth]{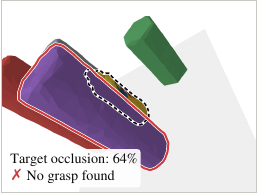}\\
        {\footnotesize (c) View 2: Entropy NBV}
    \end{minipage}%
    \hfill
    \begin{minipage}[t]{0.24\textwidth}
        \centering
        \includegraphics[width=\linewidth]{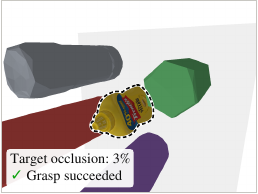}\\
        {\footnotesize (d) View 2: PrefNBV (Ours)}
    \end{minipage}
    \caption{Example episode from the simulation. Target (dashed outline) occlusion in each view: (a) initial; (b) Semantic IG NBV; (c) Entropy NBV; (d) PrefNBV. A grasp is found and succeeds only from PrefNBV's view.}
    \label{fig:teaser}
\end{figure*}
\begin{figure*}[t]
    \centering
    \begin{minipage}[t]{0.235\textwidth}
        \centering
        \includegraphics[width=\linewidth]{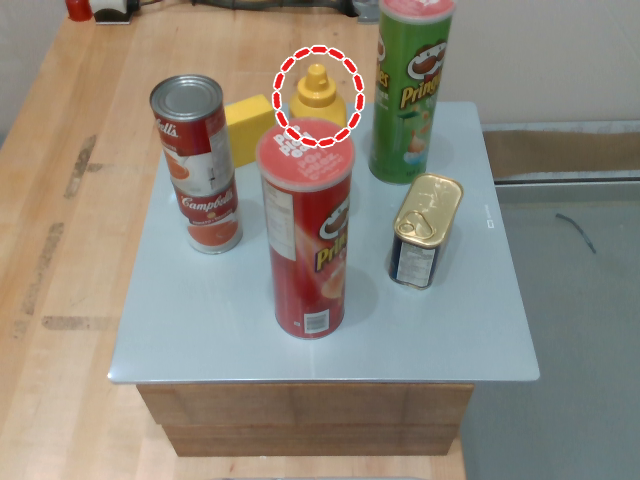}\\
        {\footnotesize (a) Scene 1}
    \end{minipage}
    \hfill
    \begin{minipage}[t]{0.235\textwidth}
        \centering
        \includegraphics[width=\linewidth]{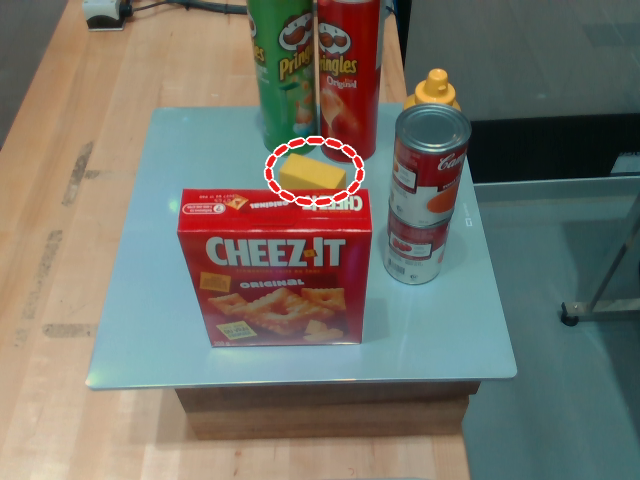}\\
        {\footnotesize (b) Scene 2}
    \end{minipage}
    \hfill
    \begin{minipage}[t]{0.235\textwidth}
        \centering
        \includegraphics[width=\linewidth]{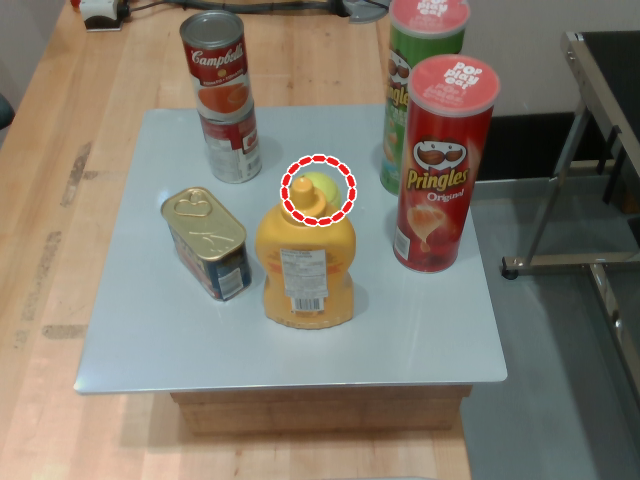}\\
        {\footnotesize (c) Scene 3}
    \end{minipage}
    \hfill
    \begin{minipage}[t]{0.235\textwidth}
        \centering
        \includegraphics[width=\linewidth]{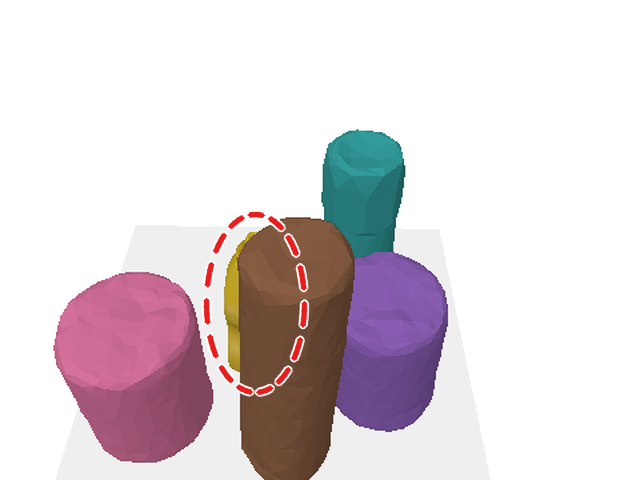}\\
        {\footnotesize (d) Simulation}
    \end{minipage}
    \caption{\textbf{Experimental test scenes}.
    (a)--(c) Initial camera observations of the three real-world scenes, with targets (a) a mustard bottle, (b) a yellow block, and (c) a tennis ball.
    (d) Example scene from the simulation environment.}
    
    \label{fig:test_scenes}
\end{figure*}

\section{Performance Validation}
\subsection{Implementation Details}
Simulation experiments and latency measurements are run on a laptop with an Intel Core Ultra 9 275HX CPU and an NVIDIA GeForce RTX 5080 GPU.
Real-world experiments are conducted on a desktop PC with an Intel Core i7-8700T CPU. PrefNBV is trained on a workstation with an NVIDIA RTX 4090 GPU, which also runs the target grounding module (Grounding DINO and SAM) in the real-world experiments. 

Our experimental platform consists of a 7-DoF Franka Emika Panda robotic arm equipped with a parallel-jaw gripper and an eye-in-hand Intel RealSense D435i RGB-D camera, as shown in Fig.~\ref{fig:real_setup}. We evaluate PrefNBV in both simulation and real-world settings, using the PyBullet physics engine~\cite{coumans2016} for simulation. In simulation, ground-truth instance segmentation masks are used for target segmentation. Test objects are selected from the YCB object set~\cite{calli2015ycb} and placed with randomized poses within the workspace. 
At each NBV step, up to $K=32$ candidate viewpoints (four elevations $\times$ eight azimuths, filtered by inverse kinematics) lie on a hemisphere of radius $r_0=0.35$\,m, and VGN grasps with predicted quality above 0.7 are retained.

\subsection{Performance of VLM Teacher for Grasp-Aware NBV}
Before evaluating the distilled policy, we first assess the reliability of the VLM teacher's grasp-aware viewpoint preferences by comparing its selected candidates against simulator-derived measures of target occlusion and grasp quality on 100 simulated scenes.
The occlusion ratio is defined as the fraction of the target's projected mask that is occluded by other objects, while grasp quality is defined as the confidence score of the highest-quality grasp proposal returned by VGN for the candidate view. These two measures are shown in Table~\ref{tab:teacher_validity} for five different view-selection methods. 

\begin{table}[t]
\centering
\setlength{\tabcolsep}{5pt}
\caption{Analysis of VLM teacher viewpoint preferences on 100 simulated scenes.}
\label{tab:teacher_validity}
\begin{tabular}{lcc}
\toprule
\textbf{Method} & \textbf{Occlusion (\%) $\downarrow$} & \textbf{Grasp Quality $\uparrow$} \\
\midrule
Initial                 & 50.7 & 0.802 \\
Random            & 13.0 & 0.908 \\
Semantic IG NBV   & 4.3  & 0.922 \\
VLM (no grasp overlay)      & \textbf{2.6}  & 0.926 \\
\textbf{VLM (grasp overlay, Ours)} & 3.2 & \textbf{0.932} \\
\bottomrule
\end{tabular}
\end{table}

Both VLM-based methods substantially reduce target occlusion compared with the initial view, random selection, and Semantic informatin gain (IG)-based NBV~\cite{kweon2026semantic}. The VLM without grasp overlays achieves the lowest residual occlusion (2.6\%), while the proposed grasp-overlay VLM yields a slightly higher occlusion ratio (3.2\%). However, the grasp-overlay condition achieves the highest grasp quality (0.932), exceeding both the no-overlay VLM (0.926) and the IG-based NBV (0.922). This tradeoff is expected because the proposed teacher is not designed to maximize target visibility alone; rather, it prioritizes viewpoints that expose regions of the target that are useful for grasping. Thus, a view with slightly greater residual occlusion can still be preferable if it provides a more favorable grasp configuration. These results support the use of grasp-aware VLM preferences as supervision for NBV selection.

\subsection{Simulation Experiments}
We evaluate system performance using the following metrics:
\begin{enumerate}
    \item \textbf{Success Rate (SR)}: The proportion of trials where the target object was successfully grasped.
    \item \textbf{Grasp Failure Rate (GFR)}: The proportion of trials where a grasp was attempted but failed during execution.
    \item \textbf{Abort Rate (AR)}: The proportion of trials in which no grasp was executed, because no valid grasp was found within the allowed viewpoints or the selected grasp could not be reached without collision.
    \item \textbf{Time (s)}: The average total time spent on viewpoint selection, camera motion, and grasp planning before grasp execution.
\end{enumerate}

We compare PrefNBV against the following baselines:
\begin{enumerate}
    \item \textbf{Initial}: A single fixed initial viewpoint, without view exploration.
    \item \textbf{Random}: Selects the next viewpoint uniformly at random from the candidate set.
    \item \textbf{Semantic IG NBV}~\cite{kweon2026semantic}: Selects the viewpoint maximizing joint occlusion-semantic information gain.
    \item \textbf{Entropy NBV}~\cite{song2025gsnbv}: Selects the viewpoint maximizing the semantic entropy of the target region.
\end{enumerate}

To evaluate robustness to occlusion, we construct 400 cluttered scenes with varying object poses and clutter configurations, in which the target object is at least 50\% occluded from the initial viewpoint. All methods use at most two viewpoints. 

Table~\ref{tab:sim_results} shows the results. PrefNBV achieves the highest SR (77.5\%). Most of this gain comes from fewer aborts: PrefNBV aborts in only 5.3\% of trials, compared with 17.8--30.3\% for the other multi-view methods.
Fig.~\ref{fig:teaser} shows an example episode. Semantic IG NBV and Entropy NBV, which maximize occlusion-semantic information gain and semantic entropy, respectively, select views that leave the target occluded, so no grasp is found. PrefNBV's view reveals the target, and the grasp succeeds.

PrefNBV has the highest GFR (17.3\%), which follows from its low AR. PrefNBV's higher SR comes from finding a reachable grasp more often. Random's low GFR (12.3\%) should be interpreted alongside its higher abort rate, since trials that end without a grasp attempt are classified as aborts rather than grasp failures. 

Time is related to camera motion to the second viewpoint. Random samples viewpoints uniformly and travels a shorter distance on average (0.41\,m versus 0.50--0.53\,m), so it is the fastest (10.22\,s). PrefNBV (12.44\,s) is within the range of the other NBV methods (12.06--12.77\,s).

\begin{table}[t]
\centering
\caption{Simulation results on 400 occluded scenes.}
\label{tab:sim_results}
\resizebox{\columnwidth}{!}{%
\begin{tabular}{lcccc}
\toprule
\textbf{Method} & \textbf{SR (\%) $\uparrow$} & \textbf{GFR (\%) $\downarrow$} & \textbf{AR (\%) $\downarrow$} & \textbf{Time (s) $\downarrow$} \\
\midrule
Initial                                  & 42.3  & 15.3 & 42.5 & -- \\
Random                                   & 58.5  & \textbf{12.3} & 30.3 & \textbf{10.22} \\
Entropy NBV~\cite{song2025gsnbv}         & 65.5  & 13.3 & 21.3 & 12.06 \\
Semantic IG NBV~\cite{kweon2026semantic} & 69.5  & 12.7 & 17.8 & 12.77 \\
\textbf{PrefNBV (Ours)}                  & \textbf{77.5}  & 17.3 & \textbf{5.3}  & 12.44 \\
\bottomrule
\end{tabular}%
}
\end{table}

\subsection{Computational Efficiency}
We evaluate the computational efficiency of PrefNBV by measuring the time required to score $K \in \{8, 32, 64\}$ candidate viewpoints, averaged over 100 runs after 10 warm-up iterations. 
CPU timings use a single thread.
For PrefNBV, the measurement includes the complete network forward pass, comprising visual feature extraction, pose and depth encoding, and candidate scoring. For Semantic IG NBV and Entropy NBV, it includes the corresponding voxel-based view evaluation.

As shown in Table~\ref{tab:latency}, the latency of the voxel-based baselines grows approximately linearly with the number of candidates
$K$, since each candidate requires a separate ray-casting pass. In contrast, PrefNBV encodes the image and target ROI once per
decision and shares these features across all candidates, resulting in nearly constant scoring latency over the tested range.
On a single CPU thread, PrefNBV is slower for $K=8$ but faster for $K\geq32$, achieving approximately a 2.3$\times$ speedup over
both baselines at $K=64$. GPU acceleration further reduces PrefNBV's complete forward-pass latency to just 9.5--9.6\,ms across all tested candidate counts. For $K=64$, this corresponds to approximately a 160$\times$ speedup over the evaluated CPU implementations of the voxel-based baselines,
which require 1.53--1.57\,s. These results demonstrate that PrefNBV can evaluate larger candidate sets with little additional scoring cost, supporting rapid view-selection decisions.

\begin{table}[t]
\centering
\caption{Computational latency (ms) for scoring $K$ candidate viewpoints.}
\label{tab:latency}
\begin{tabular}{llccc}
\toprule
\textbf{Method} & \textbf{Device} & \textbf{$K=8$} & \textbf{$K=32$} & \textbf{$K=64$} \\
\midrule
Semantic IG NBV  & CPU & 177.5 & 758.7 & 1531.7 \\
Entropy NBV      & CPU & 180.1 & 773.2 & 1566.9 \\
PrefNBV          & CPU & 664.4 & 664.6 & 663.7 \\
PrefNBV         & GPU & 9.5 & 9.5 & 9.6 \\
\bottomrule
\end{tabular}
\end{table}

\subsection{Real Robot Experiments}
We further evaluate all methods on the real robot (Fig.~\ref{fig:real_setup}) in three cluttered tabletop scenes (Fig.~\ref{fig:test_scenes}(a)--(c)). The targets are a mustard bottle, a yellow block, and a tennis ball, each largely occluded from the initial viewpoint. Instead of the ground-truth masks used in simulation, the target is segmented by the grounding module. Each method is run five times per scene with at most two viewpoints.

As shown in Table~\ref{tab:real_results}, Initial has the lowest success rate (2 of 15), as the target is largely occluded from the initial viewpoint. Random succeeds only when the sampled viewpoint happens to reveal the target (6 of 15). Entropy NBV succeeds in 8 of 15 trials, with 6 trials ending without a grasp. Semantic IG NBV is the strongest baseline (11 of 15): its viewpoints usually expose the target, and most of its failures occur during grasp execution. PrefNBV succeeds in 14 of 15 trials and does not abort in any trial.

All multi-view methods require a similar search time (6.6--8.9\,s), which is dominated by camera motion to the second viewpoint. Random is usually the fastest because its uniformly sampled viewpoints are closer to the initial view on average. 
In scenes (a) and (b), the NBV methods select viewpoints at similar distances and have similar times (8.5--8.9\,s and 8.1--8.3\,s, respectively). 
In scene (c), PrefNBV is the slowest (8.8\,s) because it selects the farthest candidate in most trials, but it succeeds in all five.

\begin{table}[t]
\centering
\caption{Real-world grasping results across test scenes.}
\label{tab:real_results}
\begin{tabular}{clcccc}
\toprule
\textbf{Scene} & \textbf{Method} &
\textbf{SR} $\uparrow$ & \textbf{GFR} $\downarrow$ & \textbf{AR} $\downarrow$ & \textbf{Time (s)} $\downarrow$ \\
\midrule

\multirow{5}{*}{(a)}
& Initial          & 1/5 & 0/5 & 4/5 & -- \\
& Random           & 2/5 & 0/5 & 3/5 & 6.9 $\pm$ 0.7 \\
& Entropy NBV       & 3/5 & 0/5 & 2/5 & 8.9 $\pm$ 0.8 \\
& Semantic IG NBV      & 4/5 & 1/5 & 0/5 & 8.9 $\pm$ 0.8 \\
& \textbf{PrefNBV} & 5/5 & 0/5 & 0/5 & 8.5 $\pm$ 0.7 \\
\midrule

\multirow{5}{*}{(b)}
& Initial          & 0/5 & 3/5 & 2/5 & -- \\
& Random           & 2/5 & 2/5 & 1/5 & 6.8 $\pm$ 0.9 \\
& Entropy NBV       & 3/5 & 1/5 & 1/5 & 8.3 $\pm$ 1.4 \\
& Semantic IG NBV     & 3/5 & 2/5 & 0/5 & 8.1 $\pm$ 1.1 \\
& \textbf{PrefNBV} & 4/5 & 1/5 & 0/5 & 8.2 $\pm$ 0.8 \\
\midrule

\multirow{5}{*}{(c)}
& Initial          & 1/5 & 1/5 & 3/5 & -- \\
& Random           & 2/5 & 0/5 & 3/5 & 6.6 $\pm$ 0.9 \\
& Entropy NBV       & 2/5 & 0/5 & 3/5 & 7.9 $\pm$ 0.4 \\
& Semantic IG NBV      & 4/5 & 0/5 & 1/5 & 7.8 $\pm$ 1.2 \\
& \textbf{PrefNBV} & 5/5 & 0/5 & 0/5 & 8.8 $\pm$ 0.4 \\
\bottomrule
\end{tabular}
\end{table}

\section{Conclusion}
We presented PrefNBV, a new next-best-view (NBV) policy for robotic grasping distilled from grasp-aware GPT-4o viewpoint preferences. 
Trained on VLM labels of candidate views overlaid with predicted grasp poses, PrefNBV learns to select viewpoints that reveal graspable regions of the target, and it scores all candidates in a single forward pass without VLM queries or candidate-view rendering. 
In simulation, PrefNBV achieved the highest success rate and the lowest abort rate among the compared NBV methods, and on a real robot it succeeded in 14 of 15 trials. 
PrefNBV currently selects a single next view based on the current observation. 

Future work will focus on learning when additional views are necessary and extending the policy to multi-step view planning that accounts for previously visited viewpoints.

\bibliographystyle{IEEEtran}
\bibliography{bibliography}

\end{document}